\documentclass[letterpaper]{article} 
\usepackage{aaai2027}  
\usepackage[hyphens]{url}  
\usepackage{graphicx} 
\newcommand{\repositorylink}[1]{%
  \leavevmode
  \pdfstartlink attr{/Border [0 0 0]} user{%
    /Subtype /Link /A << /S /URI /URI (#1) >>}%
  \url{#1}\pdfendlink}
\usepackage{natbib}  
\usepackage{caption} 
\usepackage{algorithm}
\usepackage{algorithmic}
\usepackage{natbib}  
\usepackage{caption} 
\usepackage{booktabs}
\usepackage{multirow}
\usepackage{amsmath}
\usepackage{amssymb}

\usepackage{newfloat}
\usepackage{listings}
\DeclareCaptionStyle{ruled}{labelfont=normalfont,labelsep=colon,strut=off} 
\floatstyle{ruled}
\newfloat{listing}{tb}{lst}{}
\floatname{listing}{Listing}

\usepackage{booktabs}

\title{Class-Preserving Cross-Modal Knowledge Distillation}

\author{
    Shicai Wei,
    Luyi Chen,
    Kaijie Zhang,
    Xiangyu Meng,
    Guiduo Duan\corresponding
}
\affiliations{
    University of Electronic Science and Technology of China\\
    shicaiwei@uestc.edu.cn, duanguiduo@163.com
}

\begin{document}

\maketitle

\begin{abstract}
Cross-modal knowledge distillation (CMKD) transfers knowledge between models trained on heterogeneous modalities. Recent methods improve heterogeneous knowledge transfer through adaptive response selection and feature alignment. However, they ignore class-level performance discrepancies between modalities: a globally stronger teacher can still be weaker on specific classes. They also overlook class-structure differences when transferring cross-modal knowledge. Consequently, distillation can improve overall accuracy while degrading individual classes. To address these limitations, we propose Class-Preserving Cross-Modal Knowledge Distillation (CP-CMKD). Student-Adaptive Transfer Calibration uses correctness-aware entropy to focus supervision on misclassified and uncertain samples, while native-model anchoring limits destructive class-space drift. This reduces negative transfer from unnecessary or unreliable cross-modal supervision. Cross-Modal Consensus Distillation extracts shared response and prototype relations instead of directly aligning heterogeneous knowledge. This preserves transferable class structure and reduces negative transfer caused by cross-modal incompatibility. Extensive experiments on multiple benchmarks demonstrate that CP-CMKD improves overall accuracy while reducing the number and severity of degraded classes. The code is available at \repositorylink{https://github.com/shicaiwei123/AAAI2027-CP-CMKD}.
\end{abstract}

\section{Introduction}

Knowledge Distillation (KD) has emerged as a fundamental
technique for model compression and performance improvement \cite{Hinton2015Distilling,Park2019Relational,wei2024scale}. Its success in unimodal settings relies on a natural premise: although teacher and student may differ in architecture or capacity, they infer from the same type of evidence. Cross-modal knowledge distillation (CMKD) extends this paradigm to modality-specific models that solve the same task from heterogeneous observations \cite{Gupta2016CrossModal,Thoker2019CrossModal,wei2023mmanet}. This setting is fundamentally different from conventional model compression. Because different modalities encode different discriminative cues, their knowledge is complementary but not uniformly interchangeable.

Existing CMKD studies have attempted to make heterogeneous knowledge more transferable. Early methods construct transformations between a predefined modality pair and distill knowledge from a globally stronger teacher to a weaker student \cite{Gupta2016CrossModal,Thoker2019CrossModal,wei2023privileged,wei2023msh}. These methods rely on a fixed teacher--student assignment and cannot adapt to data-dependent modality imbalance. Thus, C2KD proposes to estimate modality imbalance and soft-label misalignment to select bidirectional logit distillation \cite{Huo2024C2KD}. Its supervision, however, remains confined to output distributions and does not exploit intermediate semantic structure. FD-CMKD consequently extends cross-modal transfer from the response level to the feature level \cite{Liu2026Feature}. It decomposes cross-modal features according to their consistency, applies differentiated alignment to the resulting components, normalizes feature scales to reduce cross-modal magnitude mismatch, and introduces a shared classifier to project heterogeneous representations into a common decision space.

\begin{figure*}[t]
    \centering
    \includegraphics[width=\textwidth]{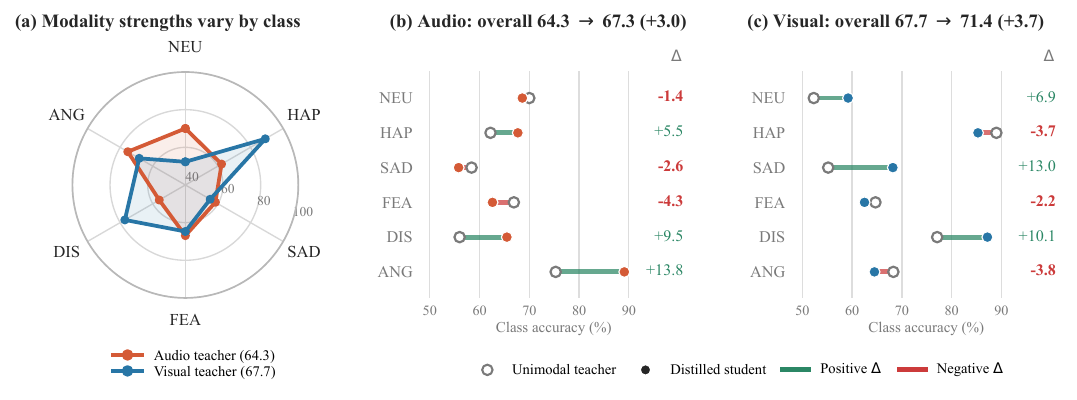}
    \caption{ Class-level performance analysis of FD-CMKD\cite{Liu2026Feature} on CREMA-D. (a) Audio and visual teachers exhibit complementary class strengths. (b)--(c) Hollow and filled circles denote unimodal teachers and distilled students, respectively. Four of the six negative class changes occur when the cross-modal teacher is weaker, whereas visual FEA and ANG deteriorate even when the audio teacher is stronger.}
    \label{fig:class_negative_transfer}
\end{figure*}

Despite advances in heterogeneous knowledge transfer, existing CMKD approaches still exhibit two limitations. First, they ignore class-level performance discrepancies between modalities. Although distillation improves overall performance, it can induce negative transfer at the class level. As shown in Figure~\ref{fig:class_negative_transfer}(a), vision exceeds audio on HAP and DIS by 26.8\% and 21.1\%, whereas audio exceeds vision on NEU and ANG by 17.7\% and 7.0\%. Figures~\ref{fig:class_negative_transfer}(b)--(c) show that distillation improves the overall audio and visual performance by 3.0\% and 3.7\%, respectively. However, audio performance decreases by 1.4\%, 2.6\%, and 4.3\% on NEU, SAD, and FEA because the visual teacher is weaker on these classes. Similarly, visual performance decreases by 3.7\% on HAP because the audio teacher is weaker. Second, existing methods ignore class-structure differences between modalities. As shown in Figure~\ref{fig:class_negative_transfer}(c), visual performance on FEA and ANG decreases by 2.2\% and 3.8\% after distillation, even though the audio teacher is stronger on both classes. These results show that stronger class performance does not necessarily guarantee transferable knowledge.

To address these limitations, we propose Class-Preserving Cross-Modal Knowledge Distillation (CP-CMKD) with two complementary modules: Student-Adaptive Transfer Calibration and Cross-Modal Consensus Distillation. Student-Adaptive Transfer Calibration combines correctness-aware entropy weighting with reference-model anchoring. Entropy focuses distillation on misclassified and uncertain samples, while reference-model anchoring constrains the student toward its native unimodal solution. This reduces class-level negative transfer from unnecessary or unreliable cross-modal supervision. Cross-Modal Consensus Distillation transfers shared class knowledge in both response and prototype spaces. Response consensus retains class responses supported by both the teacher and student, while prototype consensus retains their shared sample-to-prototype relations. This filters modality-specific conflicts and reduces distortion of the student's class structure. Together, the two modules adaptively select cross-modal supervision and transfer only shared class knowledge. Finally, extensive experiments on multiple benchmarks demonstrate the effectiveness of the proposed CP-CMKD.

Our contributions are summarized as follows:
\begin{itemize}
    \item We identify and formulate class-level negative transfer in CMKD, showing that overall improvement can conceal class degradation when the cross-modal teacher is either weaker or stronger on individual classes.
\item We propose Student-Adaptive Transfer Calibration, which combines correctness-aware entropy weighting with reference-model anchoring to focus distillation on student needs. This reduces unreliable supervision from class-wise weaker teachers.

\item We propose Cross-Modal Consensus Distillation to transfer shared class relations in response and prototype spaces. This reduces structural conflicts between modalities and mitigates class-level negative transfer even when the cross-modal teacher has stronger class performance.
\end{itemize}

\section{Related Work}

\subsection{Cross-Modal Knowledge Transfer}

Cross-modal knowledge distillation uses a source modality available during training to improve a target-modality model used at inference. Early methods transferred supervision from RGB networks to depth models \cite{Gupta2016CrossModal} and from optical flow to RGB action recognizers \cite{Thoker2019CrossModal}. Later work adapted the transfer target to different data and tasks. EvDistill reconstructs image--event pairs and transfers distribution and affinity structure to event-based models \cite{Wang2021EvDistill}. For temporal action detection, augmented RGB distillation transfers both atomic action cues and sequence-level temporal relations \cite{Dai2021AugmentedRGB}, while decomposed distillation separates RGB and motion representations before local attentive fusion \cite{Lee2023Decomposed}. Depth AnyEvent further uses image-based foundation models to generate dense depth supervision for event streams \cite{Bartolomei2025DepthAnyEvent}. These methods show that effective transfer depends on the information structure of the target task, rather than on a single universal distillation target.

Cross-modal distillation has also become central to 3D perception. X3KD transfers LiDAR knowledge to camera models across perspective-view features, bird's-eye-view (BEV) features, and detector outputs \cite{Klingner2023X3KD}. UniDistill projects heterogeneous teachers and students into a common BEV space and sparsely aligns foreground features \cite{Zhou2023UniDistill}. DistillBEV extends BEV transfer to multiple scales and temporal features \cite{Wang2023DistillBEV}, whereas STXD transfers cross-modal feature correlations and temporal relations instead of only minimizing a global feature distance \cite{Jang2023STXD}. CRKD builds camera--radar transfer around object-level and response-level structures \cite{Zhao2024CRKD}, and RCTDistill further handles range--azimuth errors, temporal misalignment, and foreground--background relations \cite{Bang2025RCTDistill}.


These methods select source modalities, teachers, paths, samples, or feature constraints. They nevertheless treat student need primarily at the modality or sample level. Our method instead uses correctness and uncertainty to regulate each student update, and adds a same-modal reference to constrain the resulting movement of the student's native class space.

\subsection{Shared Structure and Student Preservation}

Knowledge can be transferred through softened class responses \cite{Hinton2015Distilling}, pairwise relations \cite{Park2019Relational}, or intermediate representations. Cross-modal settings require an additional distinction between shared and modality-specific information. DMD separates modality-irrelevant and modality-exclusive representations and learns different transfer patterns for emotion recognition \cite{Li2023Decoupled}. XKD aligns audio and visual domains before feature distillation \cite{Sarkar2024XKD}. CorrKD decouples modality-common and modality-specific correlations when learning from complete to incomplete multimodal inputs \cite{Li2024CorrKD}. Decomposed action distillation preserves an RGB-specific branch while introducing motion knowledge through a separate branch \cite{Lee2023Decomposed}, and LabelDistill combines label-derived guidance with student-specific feature preservation \cite{Kim2024LabelDistill}.

Recent work further controls which feature components should be aligned. FD-CMKD decomposes cross-modal features by frequency, applies component-specific alignment, normalizes feature scales, and uses a shared classifier \cite{Liu2026Feature}. These approaches reduce representation mismatch and preserve modality-specific information, but their shared knowledge is defined by domains, branches, correlations, or feature components. Our response consensus instead retains class competition supported by both teacher and student, while prototype consensus retains their shared sample-to-class geometry. The same-modal reference complements these consensus targets by limiting cross-modal updates that distort class knowledge already supported by the student's native modality.

\section{Method}

\subsection{Notation  and Overview}

We consider paired observations from two modalities, indexed by $m\in\{a,v\}$, with class labels $y_i\in\{1,\ldots,C\}$. Let $\bar m$ denote the modality paired with $m$. For each modality, a frozen unimodal teacher $F_m^t$ and a trainable student $F_m^s$ produce a feature vector and classification logits,
\begin{equation}
 (\mathbf{f}_{m,i}^{t},\mathbf{z}_{m,i}^{t})=F_m^t(x_{m,i}),\qquad
 (\mathbf{f}_{m,i}^{s},\mathbf{z}_{m,i}^{s})=F_m^s(x_{m,i}).
\end{equation}
For student $F_m^s$, $F_{\bar m}^t$ provides cross-modal knowledge, while $F_m^t$ provides a same-modality reference. Both teachers are frozen. The two student directions are optimized symmetrically.

For compact notation, define the temperature-scaled categorical distribution
\begin{equation}
 \pi_c(\mathbf{z};T)=\frac{\exp(z_c/T)}{\sum_{k=1}^{C}\exp(z_k/T)}.
\end{equation}
When a target distribution contains student outputs, the target is detached from the gradient graph and remains fixed within the current update.

\begin{figure*}[t]
  \centering
  \includegraphics[width=0.95\textwidth]{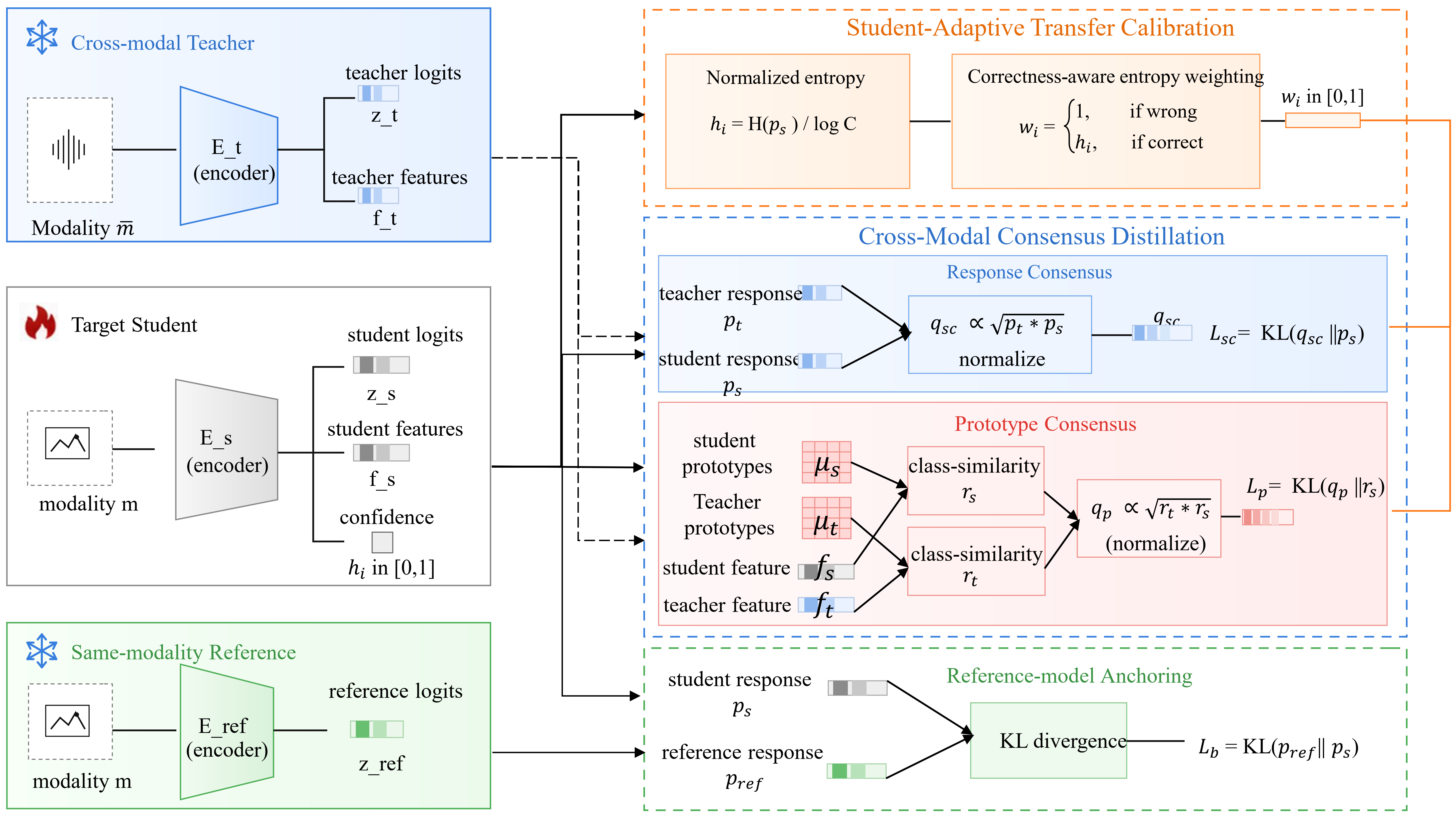} 
  \caption{Overview of the proposed Class-Preserving Cross-Modal Knowledge Distillation (CP-CMKD). Student-Adaptive Transfer Calibration determines when to transfer by assigning correctness-aware entropy weights. Cross-Modal Consensus Distillation determines what to transfer by constructing shared targets in response and prototype spaces. Reference-model anchoring further constrains the student from excessively deviating from its unimodal baseline.}
    \label{fig:method_overview}
\end{figure*}

Our framework augments the underlying CMKD objective, denoted by $\mathcal{L}_{\mathrm{base}}$, with two modules. Student-Adaptive Transfer Calibration combines correctness-aware entropy weighting with reference-model anchoring. Cross-Modal Consensus Distillation constructs shared targets in response and prototype spaces. Figure~\ref{fig:method_overview} presents one transfer direction; the opposite direction exchanges $m$ and $\bar m$.

\subsection{Student-Adaptive Transfer Calibration}

Uniform cross-modal supervision can overwrite predictions that the student already handles well. To reduce class-level degradation from unnecessary transfer, we propose Student-Adaptive Transfer Calibration. It uses correctness-aware entropy weighting to focus distillation on samples that need correction and reference-model anchoring to preserve the student's native class knowledge.

\paragraph{Correctness-aware entropy weighting.}
To concentrate cross-modal supervision on student errors and uncertainty, we weight each sample by both prediction correctness and entropy. Correctness is necessary because entropy alone would assign a small weight to an overconfident error that still requires correction.

For student modality $m$, let $\mathbf{p}_{m,i}^{s}=\pi(\mathbf{z}_{m,i}^{s};1)$. Its normalized entropy is
\begin{equation}
 h_{m,i}=-\frac{1}{\log C}\sum_{c=1}^{C}p_{m,i,c}^{s}\log p_{m,i,c}^{s},
 \qquad h_{m,i}\in[0,1].
\end{equation}
The distillation weight is
\begin{equation}
 w_{m,i}=\begin{cases}
 1, & \arg\max_c z_{m,i,c}^{s}\neq y_i,\\
 h_{m,i}, & \arg\max_c z_{m,i,c}^{s}=y_i.
 \end{cases}
 \label{eq:entropy_weight}
\end{equation}
Every student error therefore receives the full distillation weight, including low-entropy errors. For a correct prediction, the weight decreases as the student becomes more confident and increases when the prediction remains uncertain. This rule weights the response- and prototype-consensus losses. Reference-model anchoring remains unweighted so that its constraint does not disappear on confident samples.

To prevent the loss scale from varying with the number of confident predictions in a batch, we normalize the weighted per-sample divergences $d_i$ as
\begin{equation}
 \mathcal{R}_w(\{d_i\})=\frac{\sum_{i=1}^{N}w_{m,i}d_i}
 {\sum_{i=1}^{N}w_{m,i}+\epsilon},
 \label{eq:weighted_reduction}
\end{equation}
where $\epsilon$ prevents division by zero. Normalization by the total weight keeps the effective loss scale from changing only because the batch contains more confident correct predictions.

\paragraph{Reference-model anchoring.}
Sample-wise weighting controls transfer strength, but shared parameter updates can still shift classes already represented well by the student modality. To limit this drift, we anchor the student to the frozen same-modality reference $F_m^t$. Define
\begin{equation}
 \mathbf{b}_{m,i}=\pi(\mathbf{z}_{m,i}^{t};T_b),\qquad
 \widetilde{\mathbf{p}}_{m,i}^{s}=\pi(\mathbf{z}_{m,i}^{s};T_b).
\end{equation}
The reference-model anchoring loss is
\begin{equation}
 \mathcal{L}_{b}^{m}=T_b^2\frac{1}{N}\sum_{i=1}^{N}
 D_{\mathrm{KL}}\left(
 \mathbf{b}_{m,i}\,\|\,\widetilde{\mathbf{p}}_{m,i}^{s}
 \right).
 \label{eq:baseline_loss}
\end{equation}
This term contains no cross-modal target and is not entropy weighted. Rather than rejecting an update, it penalizes excessive deviation from class knowledge supported by the student's native modality. Correctness-aware entropy weighting and reference-model anchoring therefore reduce class-level negative transfer by controlling both the strength of cross-modal supervision and the resulting model drift.

\subsection{Cross-Modal Consensus Distillation}

Transfer calibration controls the strength of cross-modal supervision, but it does not determine whether the teacher's class relations are compatible with the student. Transferring relations supported only by the teacher can therefore distort the student's class structure. To reduce this structural conflict, we propose Cross-Modal Consensus Distillation, which transfers class relations jointly supported by both modalities in response and prototype spaces.

\paragraph{Response consensus.}
To avoid copying teacher responses that conflict with the student, response consensus constructs a target from class probabilities supported by both distributions. For student modality $m$, define
\begin{equation}
 \mathbf{p}_{m,i}^{s}=\pi(\mathbf{z}_{m,i}^{s};T_{\mathrm{sc}}),\qquad
 \mathbf{p}_{\bar m,i}^{t}=\pi(\mathbf{z}_{\bar m,i}^{t};T_{\mathrm{sc}}).
\end{equation}
The shared response target is the normalized geometric mean
\begin{equation}
 q_{m,i,c}^{\mathrm{sc}}=
 \frac{\sqrt{p_{m,i,c}^{s}p_{\bar m,i,c}^{t}}}
 {\sum_{k=1}^{C}\sqrt{p_{m,i,k}^{s}p_{\bar m,i,k}^{t}}+\epsilon}.
 \label{eq:sc_target}
\end{equation}
The student factor in Eq.~\eqref{eq:sc_target} is detached. The geometric mean acts as an agreement target: a class receives a large probability only when it is supported by both distributions, while a class favored only by the cross-modal teacher is attenuated. The response-consensus loss is
\begin{equation}
 \mathcal{L}_{\mathrm{sc}}^{m}=
 T_{\mathrm{sc}}^2\,
 \mathcal{R}_w\left(
 \left\{D_{\mathrm{KL}}\left(
 \mathbf{q}_{m,i}^{\mathrm{sc}}\,\|\,\mathbf{p}_{m,i}^{s}
 \right)\right\}_{i=1}^{N}
 \right).
 \label{eq:sc_loss}
\end{equation}
This loss transfers class competition in the output space without requiring the student to reproduce the raw teacher response.

\paragraph{Prototype consensus.}
Response consensus acts only on classifier outputs and does not preserve how samples are organized around classes in feature space. To transfer compatible class geometry without directly aligning heterogeneous features, prototype consensus compares sample-to-class relations within each modality. We maintain a prototype bank for every teacher and student modality. Let $\boldsymbol{\mu}_{m,c}^{s}$ and $\boldsymbol{\mu}_{m,c}^{t}$ denote the stored prototypes of class $c$. For a mini-batch subset $\mathcal{B}_c$ belonging to class $c$, the observed class mean is
\begin{equation}
 \widehat{\boldsymbol{\mu}}_{m,c}=
 \frac{1}{|\mathcal{B}_c|}\sum_{i\in\mathcal{B}_c}
 \operatorname{Norm}(\mathbf{f}_{m,i}).
 \label{eq:prototype_batch_mean}
\end{equation}
A previously initialized prototype is then updated by exponential moving average,
\begin{equation}
 \boldsymbol{\mu}_{m,c}\leftarrow
 \operatorname{Norm}\left(
 \rho\boldsymbol{\mu}_{m,c}+(1-\rho)\widehat{\boldsymbol{\mu}}_{m,c}
 \right),
 \label{eq:prototype_update}
\end{equation}
where $\rho$ is the prototype momentum. The first observation of a class initializes its prototype directly as $\widehat{\boldsymbol{\mu}}_{m,c}$.

For sample $i$, the student and cross-modal teacher induce class-similarity distributions
\begin{align}
 r_{m,i,c}^{s}&=\operatorname{softmax}_c\left(
 \frac{\cos(\mathbf{f}_{m,i}^{s},\boldsymbol{\mu}_{m,c}^{s})}{\tau_p}
 \right),\\
 r_{\bar m,i,c}^{t}&=\operatorname{softmax}_c\left(
 \frac{\cos(\mathbf{f}_{\bar m,i}^{t},\boldsymbol{\mu}_{\bar m,c}^{t})}{\tau_p}
 \right),
\end{align}
where $\tau_p$ controls the sharpness of prototype assignments. We again retain their shared support through
\begin{equation}
 q_{m,i,c}^{p}=
 \frac{\sqrt{r_{m,i,c}^{s}r_{\bar m,i,c}^{t}}}
 {\sum_{k=1}^{C}\sqrt{r_{m,i,k}^{s}r_{\bar m,i,k}^{t}}+\epsilon}.
 \label{eq:proto_target}
\end{equation}
The prototype-consensus loss is
\begin{equation}
 \mathcal{L}_{p}^{m}=
 \mathcal{R}_w\left(
 \left\{D_{\mathrm{KL}}\left(
 \mathbf{q}_{m,i}^{p}\,\|\,\mathbf{r}_{m,i}^{s}
 \right)\right\}_{i=1}^{N}
 \right).
 \label{eq:proto_loss}
\end{equation}
The two consensus targets are complementary. Response consensus transfers agreement in classifier outputs, whereas prototype consensus transfers agreement in distances to class prototypes inside each modality's own feature space. The former preserves shared class competition at the decision layer; the latter preserves shared class-relative geometry without directly matching heterogeneous feature vectors. Together, they reduce structural conflicts by transferring only class relations supported by both modalities.

\subsection{Training Objective}

We combine transfer calibration and consensus distillation with the unchanged underlying CMKD objective. For each student modality, the method-specific objective is
\begin{equation}
 \mathcal{L}_{\mathrm{dist}}^{m}=
 \lambda_{\mathrm{sc}}\mathcal{L}_{\mathrm{sc}}^{m}
 +\lambda_{p}\mathcal{L}_{p}^{m}
 +\lambda_{b}^{m}\mathcal{L}_{b}^{m}.
 \label{eq:modality_objective}
\end{equation}
The complete bidirectional objective is
\begin{equation}
 \mathcal{L}_{\mathrm{total}}=
 \mathcal{L}_{\mathrm{base}}
 +\sum_{m\in\{a,v\}}\mathcal{L}_{\mathrm{dist}}^{m}.
 \label{eq:total_objective}
\end{equation}
Here $\mathcal{L}_{\mathrm{base}}$ contains the unchanged objective terms and training infrastructure of the underlying CMKD framework. They remain active during training but are not part of our claimed contribution. The first two terms in Eq.~\eqref{eq:modality_objective} implement response and prototype consensus, while the final term provides reference-model anchoring. Correctness-aware entropy weights the two consensus losses on a per-sample basis.

\newcommand{\pendingresult}{\textcolor{red}{TBD}}

\newcommand{\cremaTeacherA}{67.30}
\newcommand{\cremaTeacherV}{68.70}
\newcommand{\aveTeacherA}{65.42}
\newcommand{\aveTeacherV}{38.81}
\newcommand{\ksTeacherA}{50.40}
\newcommand{\ksTeacherV}{60.81}
\newcommand{\crisisTeacherT}{81.47}
\newcommand{\crisisTeacherI}{76.65}

\newcommand{\oursCremaA}{69.0}
\newcommand{\oursCremaV}{73.1}
\newcommand{\oursAveA}{67.7}
\newcommand{\oursAveV}{45.8}
\newcommand{\oursKsA}{\pendingresult}
\newcommand{\oursKsV}{\pendingresult}
\newcommand{\oursCrisisT}{\pendingresult}
\newcommand{\oursCrisisI}{\pendingresult}


\section{Experiments}

\subsection{Experimental Setup}

\paragraph{Datasets.}
We evaluate bidirectional cross-modal distillation on four classification
benchmarks. CREMA-D contains 7,442 audio-visual emotion clips from six classes;
we use 6,698 clips for training and 744 for testing
\cite{Cao2014CREMAD}. AVE contains 4,143 videos from 28 audio-visual event
classes and follows the official train/validation/test split
\cite{Tian2018AVE}. Kinetics-Sounds (KS) is an audio-visual subset of Kinetics
whose categories can be recognized from both sound and appearance
\cite{Arandjelovic2017LookListen}. After removing unavailable videos, our
recovered split contains 23,183 training clips, 1,633 test clips, and 33
classes. CrisisMMD pairs tweet text with disaster images
\cite{Alam2018CrisisMMD}. We use the five-class agreed-label humanitarian
split, containing 6,126/998/955 train/validation/test examples.

\begin{table*}[t]
\centering
\small
\setlength{\tabcolsep}{8.0pt}
\renewcommand{\arraystretch}{1.2}

\begin{tabular}{llcccccccc}
\toprule
\multirow{2}{*}{Category} & \multirow{2}{*}{Method} &
\multicolumn{2}{c}{CREMA-D} &
\multicolumn{2}{c}{AVE} &
\multicolumn{2}{c}{Kinetics-Sounds} &
\multicolumn{2}{c}{CrisisMMD}\\
\cmidrule(lr){3-4}\cmidrule(lr){5-6}
\cmidrule(lr){7-8}\cmidrule(lr){9-10}
& & A & V & A & V & A & V & T & V\\
\midrule
Uni-Modal & w/o KD &
64.3 & 67.7 & 65.4 & 38.8 & 52.4 & 58.8 &
{79.0} & {70.5}\\
\midrule
\multirow{5}{*}{Logits}
& Logit & 66.6 & 66.5 & 63.0 & 39.1 & 50.2 & 59.2 & 78.5 & 70.3\\
& DIST  & 67.1 & 67.0 & 64.2 & 40.3 & 50.9 & 59.6 & 79.0 & 70.8\\
& DML   & 60.0 & 64.0 & 62.2 & 40.8 & 48.4 &58.3 & 77.3 & 69.8\\
& NKD   & 66.7 & 65.7 & 63.0 & 38.5 & 50.0 & 58.9 & 78.2 & 70.0\\
& DKD   & 65.9 & 65.5 & 63.2 & 38.2 & 49.4 & 58.4 & 79.2 & 70.6\\
\midrule
\multirow{4}{*}{Feature}
& Feat & 66.0 & 66.3 & 61.5 & 39.6 & 51.2 & 59.7 & 78.8 & 70.5\\
& PKD  & 65.4 & 67.1 & 61.0 & 41.0 & 49.6 & 60.3 & 78.5 & 70.7\\
& OFD  & 65.8 & 64.8 & 61.2 & 39.6 & 52.8 & 60.0 & 79.2 & 70.9\\
& AFD  & 66.2 & 63.0 & 64.5 & 39.0 & 52.1 & 60.2 & 76.8 & 71.1\\
\midrule
\multirow{3}{*}{Cross-Modal}
& C2KD &
65.8 & 69.7 & 64.5 & 41.2 & 53.6 & 58.7 & 77.8 & 69.2\\
& FD-CMKD &
{67.3} & {71.4} &
{66.2} & {43.2} &
{51.3} & {60.4} & 79.2 & 71.2\\
& CP-CMKD &
\textbf{69.0} & \textbf{73.1} &
\textbf{67.7} & \textbf{45.8} &
\textbf{56.9} & \textbf{62.4} &
\textbf{81.5} & \textbf{73.0}\\
\bottomrule
\end{tabular}
\caption{Comparison on audio--visual and image--text classification tasks.
The metric is top-1 accuracy (\%). ``A'', ``V'', and ``T'' denote audio,
visual, and text, respectively.The best result is in bold.}
\label{tab:main_projected_results}
\end{table*}


\begin{table*}[t]
\centering
\small
\setlength{\tabcolsep}{7pt}

\begin{tabular}{lcccccccccc}
\toprule
Method & Uni & Logit & DIST & DKD & Feat & PKD & AFD & C2KD &
FD-CMKD & CP-CMKD \\
\midrule
Depth
& 30.9 & 29.7 & 32.3 & 32.5 & 29.4 & 31.0 & 30.2 & 31.8
& {33.2} & \textbf{34.6} \\
RGB
& 34.1 & 32.8 & 34.9 & 35.3 & 32.8 & 33.7 & 32.7 & 34.8
& {36.9} & \textbf{38.9} \\
\bottomrule
\end{tabular}
\caption{Comparison on semantic segmentation. The metric is mean Intersection
over Union (mIoU, \%). The best result is in bold.}
\label{tab:segmentation}
\end{table*}

\begin{table*}[t]
\centering

\setlength{\tabcolsep}{4.0pt}

\begin{tabular}{llcccccccc}
\toprule
Module & Variant & Entropy & Anchor & Response & Prototype &
\multicolumn{2}{c}{CREMA-D} & \multicolumn{2}{c}{AVE}\\
\cmidrule(lr){7-8}\cmidrule(lr){9-10}
& & & & & & A & V & A & V\\
\midrule
Calibration
& w/o Calibration
&  &  & $\checkmark$ & $\checkmark$
& $65.6$ & $70.7$
& $63.9$ & $43.8$\\
& w/o Entropy
&  & $\checkmark$ & $\checkmark$ & $\checkmark$
& $68.3$ & $71.6$
& $66.9$ & $44.5$\\
& w/o Anchor
& $\checkmark$ &  & $\checkmark$ & $\checkmark$
& 66.1 & 71.5
& $64.4$ & $45.2$\\
\midrule
Consensus
& w/o Consensus
& $\checkmark$ & $\checkmark$ &  &
& $66.8$ & $70.6$
& $65.7$ & $42.8$\\
& w/o Response
& $\checkmark$ & $\checkmark$ &  & $\checkmark$
& $67.7$ & $71.5$
& $66.4$ & $44.5$\\
& w/o Prototype
& $\checkmark$ & $\checkmark$ & $\checkmark$ &
& $68.1$ & $71.8$
& $67.2$ & $45.0$\\
\midrule
Full
& Full model
& $\checkmark$ & $\checkmark$ & $\checkmark$ & $\checkmark$
& \textbf{\oursCremaA} & \textbf{\oursCremaV}
& \textbf{\oursAveA} & \textbf{\oursAveV}\\
\bottomrule
\end{tabular}
\caption{Ablation study on CREMA-D and AVE. Entropy denotes
correctness-aware entropy weighting; Anchor denotes reference-model anchoring;
Response and Prototype denote response and prototype consensus, respectively.}
\label{tab:ablation}
\end{table*}

\begin{figure*}[h]
\centering
\includegraphics[width=\textwidth]{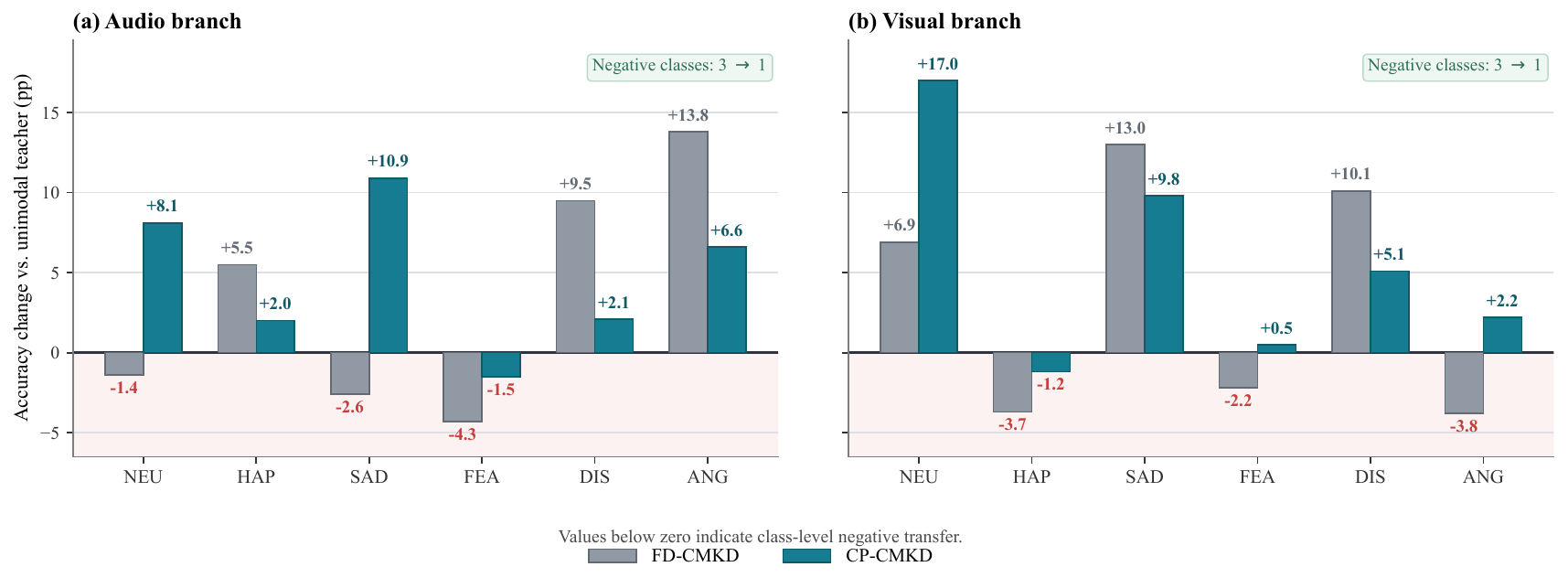}
\caption{Class-level accuracy changes relative to the corresponding unimodal
teacher on CREMA-D. Positive values indicate improvement, while negative
values indicate class-level negative transfer. CP-CMKD reduces the number of
degraded classes from three to one for both audio and visual branches.}
\label{fig:cremad_class_delta}
\end{figure*}

\paragraph{Experimental Settings.}
For CREMA-D, AVE, and KS, both modality branches use ResNet-18
\cite{He2016ResNet}. Audio is represented as a spectrogram, while the visual
branch receives one frame on CREMA-D and three uniformly sampled frames on AVE
and KS. The spectrogram sizes are $257\times299$, $257\times1004$, and
$129\times626$, respectively. Random crop and horizontal flip are applied to
training images, and deterministic center-frame evaluation is used at test
time. On CrisisMMD, the text branch uses BERT-base with masked mean pooling
\cite{Devlin2019BERT}, and the image branch uses MobileNetV2
\cite{Sandler2018MobileNetV2}.

\paragraph{Training Protocol.}
We first train the same-modality teachers and then freeze their parameters. For the audio--visual datasets, all students are randomly initialized and optimized using SGD for 100 epochs. We set the momentum to $0.9$, the batch size to 64, and the initial learning rate to $10^{-2}$ with polynomial decay. For CrisisMMD, the text branch is initialized with BERT and optimized using Adam with a learning rate of $10^{-5}$ for 20 epochs. The visual branch follows the same SGD protocol as the audio--visual experiments. We use a unified configuration across all audio--visual datasets, with $\lambda_{\mathrm{sc}}=\lambda_p=0.3$, prototype temperature $\tau_p=0.2$, and baseline temperature $T_b=4$.


\paragraph{Evaluation.}
We report top-1 test accuracy for each modality-specific student. To measure
class-level transfer, we compare each student with its corresponding unimodal
teacher.

\subsection{Comparison with Existing Methods}

Table~\ref{tab:main_projected_results} compares CP-CMKD with logit-based,
feature-based, and cross-modal distillation methods. CP-CMKD achieves the best
performance on all four datasets and all modality branches. Compared with the
strongest baseline, FD-CMKD, CP-CMKD improves the audio and visual branches
by 1.2\%/1.2\% on CREMA-D, 1.5\%/3.6\% on AVE,
1.6\%/2.0\% on Kinetics-Sounds, and 2.3\%/1.8\% on
CrisisMMD.

The improvements are consistent across both audio--visual and image--text
tasks. In particular, the larger gain on the AVE visual branch shows that
CP-CMKD can effectively transfer complementary knowledge to a relatively weak
student modality. Meanwhile, the gains on the other branches indicate that
the method does not rely on a fixed strong-to-weak transfer direction. These
results demonstrate the effectiveness and generality of the proposed
student-adaptive and consensus-based distillation framework.

\subsection{Comparison on Semantic Segmentation}

\paragraph{Dataset.}
We evaluate dense cross-modal transfer on NYU-Depth V2
\cite{Wofk2019FastDepth}. The dataset contains 1,449 aligned RGB--depth
pairs with pixel-level annotations for 40 semantic classes. We follow the
standard split with 795 training images and 654 test images. RGB and depth
inputs are resized to \(480\times640\). Pixels without valid annotations are
assigned an ignore label and excluded from training and evaluation.

\paragraph{Experimental Settings.}
Following C2KD and FD-CMKD \cite{Huo2024C2KD,Liu2026Feature}, both RGB and
depth branches use DeepLab V3+ with a ResNet-18 backbone
\cite{Chen2018DeepLabV3Plus}. The backbone is initialized with ImageNet
pretrained weights \cite{Deng2009ImageNet}. All models are trained for 50 epochs with a batch size of 16. We use SGD with
an initial learning rate of \(0.01\), momentum \(0.9\), and weight decay
\(10^{-4}\). The learning rate follows polynomial decay with power \(0.9\).
We report mean Intersection over Union (mIoU) over the 40 semantic classes.

\paragraph {Comparison.} As shown in Table~\ref{tab:segmentation},
CP-CMKD achieves \(34.6\%\) mIoU on depth and \(38.9\%\) on RGB,
outperforming FD-CMKD by \(1.4\) and \(2.0\) points, respectively. It also
improves the corresponding unimodal models by \(3.7\) and \(4.8\) points.
These results show that CP-CMKD generalizes from classification to dense
prediction tasks.

\subsection{Ablation Studies}

Table~\ref{tab:ablation} evaluates the two modules on CREMA-D and AVE.
Removing any component degrades both modality branches, confirming that all
components contribute to the final performance.

\paragraph{Student-Adaptive Transfer Calibration.}
Removing entropy weighting decreases performance by 0.7\%/1.5\% on
CREMA-D and 0.7\%/2.3\% on AVE. Removing reference-model anchoring
causes larger drops on the audio branches, reaching 2.9\% on
CREMA-D and 3.2\% on AVE. Removing the complete calibration module
further reduces performance. These results show that entropy weighting adapts
the transfer strength, while reference anchoring preserves the student's
native knowledge.

\paragraph{Cross-Modal Consensus Distillation.}
Removing both consensus objectives decreases performance by 2.2\%/2.5\%
on CREMA-D and 1.9\%/4.0\% on AVE. Removing either response
consensus or prototype consensus also degrades all branches. Response
consensus provides larger gains, especially on the AVE visual branch, while
prototype consensus contributes consistent improvements. This confirms that
the two objectives provide complementary supervision in the response and
feature spaces.

\subsection{Class-Level Analysis}

Figure~\ref{fig:cremad_class_delta} compares class-level transfer between
FD-CMKD and CP-CMKD. For the audio branch, FD-CMKD degrades NEU, SAD, and FEA
by 1.4\%, 2.6\%, and 4.3\%. CP-CMKD improves NEU and SAD by
8.1\% and 10.9\% and reduces the FEA drop to 1.5\%. For
the visual branch, FD-CMKD degrades HAP, FEA, and ANG by 3.7\%, 2.2\%,
and 3.8\%. CP-CMKD improves FEA and ANG by 0.5\% and 2.2\%
and reduces the HAP drop to 1.2\%. Therefore, CP-CMKD reduces
the number of degraded classes from three to one in both branches. This demonstrates that the proposed CP-CMKD can reduce the negative transfer among different classes.

\section{Conclusion}

In this work, we reveal the class-level negative transfer in cross-modal knowledge distillation. We showed that negative transfer occurs when the cross-modal teacher is weaker on a class and can persist even when the teacher is stronger because heterogeneous knowledge may disrupt the student's native class structure. To address these problems, we proposed Class-Preserving Cross-Modal Knowledge Distillation (CP-CMKD). Student-Adaptive Transfer Calibration selects when cross-modal supervision is needed and constrains harmful deviation from native class knowledge. Cross-Modal Consensus Distillation determines what to transfer by retaining response and prototype relations supported by both modalities. Experiments on CREMA-D, AVE, Kinetics-Sounds, and CrisisMMD demonstrate consistent improvements over existing methods. Class-level analysis further shows that CP-CMKD reduces the number and severity of degraded classes, providing more reliable cross-modal knowledge transfer.

\bibliography{aaai2027}

\clearpage
\section{Appendix}

\subsection{Mitigating Class-Level Degradation on AVE}
\label{sec:ave_class_degradation}

We evaluate class-level degradation on AVE, which contains 28 classes.
Table~\ref{tab:ave_class_degradation} shows that reference anchoring reduces
the number of degraded classes from 10 to 6 for Audio and from 8 to 3 for
Visual, while improving overall accuracy.

For multi-class tasks, the number of degraded classes does not capture
the severity of degradation. We therefore also report the average centered
gain of the worst 5 and 10 classes. For each class, let
\begin{equation}
\Delta_c=a_c^{s}-a_c^{\mathrm{native}},\qquad
\widetilde{\Delta}_c=\Delta_c-\frac{1}{C}\sum_{j=1}^{C}\Delta_j.
\end{equation}
Sorting the centered gains in ascending order gives
\begin{equation}
W_k=\frac{1}{k}\sum_{j=1}^{k}\widetilde{\Delta}_{(j)},
\qquad k\in\{5,10\},
\end{equation}
where higher values indicate a less severe lower-tail deficit.
Centering removes a uniform shift in class gains, allowing the comparison
to focus on their imbalance. Each variant ranks its own class gains.

Anchoring improves Audio $W_5/W_{10}$ from $-23.52/-14.69$ to
$-15.41/-10.52$ points and Visual from $-22.23/-15.70$ to
$-13.76/-9.92$ points. Together with the reduced number of degraded
classes, these results show that anchoring mitigates class-level
degradation and reduces lower-tail deficits while improving overall accuracy.

\begin{table}[t]
\centering
\small
\setlength{\tabcolsep}{4pt}
\begin{tabular}{llrrrr}
\toprule
Branch & Variant & Acc.$\uparrow$ & Deg.$\downarrow$
       & $W_5\uparrow$ & $W_{10}\uparrow$ \\
\midrule
Audio  & w/o Anchor & 65.42 & 10/28 & $-23.52$ & $-14.69$ \\
Audio  & + Anchor  & \textbf{67.7} & \textbf{6/28}
       & $\mathbf{-15.41}$ & $\mathbf{-10.52}$ \\
\midrule
Visual & w/o Anchor & 43.28 & 8/28 & $-22.23$ & $-15.70$ \\
Visual & + Anchor  & \textbf{45.8} & \textbf{3/28}
       & $\mathbf{-13.76}$ & $\mathbf{-9.92}$ \\
\bottomrule
\end{tabular}
\caption{Controlled Anchor ablation on AVE. Acc.: overall accuracy (\%);
Deg.: classes below the corresponding unimodal reference;
$W_5$ and $W_{10}$: worst-$k$ mean centered gains (percentage points).}
\label{tab:ave_class_degradation}
\end{table}

\end{document}